\documentclass[10pt,twocolumn]{article}

\usepackage[letterpaper,top=0.8in,bottom=0.85in,left=0.68in,right=0.68in,columnsep=0.25in]{geometry}
\usepackage[utf8]{inputenc}
\usepackage[T1]{fontenc}
\usepackage{mathptmx}
\usepackage{microtype}
\usepackage{xcolor}
\usepackage{graphicx}
\usepackage{booktabs}
\usepackage{multirow}
\usepackage{array}
\usepackage{amsmath,amssymb,amsthm}
\usepackage{mathtools}
\usepackage{algorithm}
\usepackage{algpseudocode}
\usepackage{subcaption}
\usepackage{enumitem}
\usepackage[numbers,sort&compress]{natbib}
\usepackage{tikz}
\usepackage{pgfplots}
\pgfplotsset{compat=1.18}
\usetikzlibrary{arrows.meta,positioning,shapes.geometric,fit,calc,backgrounds,patterns}

\definecolor{navy}{HTML}{1B365D}
\definecolor{tealc}{HTML}{0E7C7B}
\definecolor{amberc}{HTML}{D97706}
\definecolor{crimsonc}{HTML}{B91C1C}
\definecolor{slatec}{HTML}{475569}
\definecolor{lightblue}{HTML}{EBF3FA}
\definecolor{lightteal}{HTML}{E6F5F5}
\definecolor{lightamber}{HTML}{FEF3C7}
\definecolor{lightred}{HTML}{FEE2E2}

\usepackage[colorlinks=true,linkcolor=navy,citecolor=tealc,urlcolor=navy]{hyperref}

\newtheorem{theorem}{Theorem}
\newtheorem{proposition}{Proposition}
\newtheorem{remark}{Remark}

\setlist[itemize]{leftmargin=1.3em,topsep=2pt,itemsep=1pt}
\setlist[enumerate]{leftmargin=1.5em,topsep=2pt,itemsep=1pt}
\newcommand{\R}{\mathbb{R}}
\newcommand{\E}{\mathbb{E}}

\newcommand{\qtil}{\tilde{\mathbf{q}}}
\newcommand{\kvec}{\mathbf{k}}
\newcommand{\vvec}{\mathbf{v}}
\newcommand{\muvec}{\boldsymbol{\mu}}
\newcommand{\vbar}{\bar{\mathbf{v}}}
\newcommand{\Sig}{\boldsymbol{\Sigma}}
\newcommand{\Ckv}{\mathbf{C}_{KV}}
\newcommand{\method}{\textsc{Birch-TC}}
\newcommand{\methodhp}{\textsc{Birch-hp}}
\newcommand{\methoddrop}{\textsc{Birch-drop}}

\title{\vspace{-1.2em}\textbf{Treecode Attention: Multipole Far-Field Approximations for Sub-Linear Long-Context LLM Decoding on GPUs}}

\author{
  B\'erenger Bramas\thanks{Preprint. Code and experimental logs available in the accompanying repository.
                            \url{https://gitlab.inria.fr/bramas/treecode-attention}} \\
  \small Inria, CAMUS Team, France \\
  \small ICube, ICPS Team, France \\
  \small University of Strasbourg, France \\
  \small berenger.bramas@inria.fr
\and
  Cl\'ement Flint \\
  \small Inria, CAMUS Team, France \\
  \small ICube, ICPS Team, France \\
  \small University of Strasbourg, France
}
\date{}

\begin{document}

\maketitle

\begin{abstract}
Autoregressive decoding of long-context Large Language Models (LLMs) is fundamentally memory-bandwidth bound: each generated token streams the entire Key--Value (KV) cache from GPU HBM/GDDR at an arithmetic intensity bounded by the Grouped-Query Attention (GQA) ratio $G \in \{4,7\}$, orders of magnitude below modern GPU compute ridge points. Existing sparse KV-cache methods mitigate bandwidth by \emph{discarding} unselected tokens, which degrades perplexity and distributional fidelity on diffuse or long-range contexts whenever budgets fall below 15--20\%. Drawing inspiration from Barnes--Hut treecodes and high-order multipole expansions in $N$-body physics, we introduce \textbf{\method{}}, a training-free, 100\% GPU-resident multipole treecode for KV-cache attention that replaces hard token eviction with a continuous, query-adaptive four-tier evaluation: exact sinks/recent tokens, exact particle-to-particle (P2P) evaluation on critical leaves, rank-$r$ spectral quadrupole ($p=2$) far-field corrections (M2P) derived via Stein's identity, and monopole ($p=0$) approximations for negligible clusters. Because autoregressive decoding evaluates $N$ KV sources against only $G \ll N$ target queries in high dimension ($d=128$), we show why a metric-clustered multipole treecode (P2M + M2P + P2P over BIRCH balls) is strictly better suited than either spatial octrees or full all-to-all Fast Multipole (M2L) formulations. To execute this pipeline efficiently on GPUs, we co-design (i) a zero-padding CSR-packed Structure-of-Arrays (SoA) memory layout with five CUDA-Graph-safe fused Triton kernels using 64-wide Tensor Core tiles across all four tiers and zero host synchronization, and (ii) a 100\% GPU multi-block BIRCH index builder and online flusher ($2.53\,\mu\text{s}/\text{tok}$) leveraging matrix-free Cholesky-QR subspace iteration. On an NVIDIA RTX~5090 (Blackwell), our isolated attention kernel achieves \textbf{1,760~GB/s} (\textbf{98.2\%} of GDDR7 peak) and up to \textbf{7.37$\times$} speedup over cuDNN SDPA at 256k context (and \textbf{1.93$\times$--2.00$\times$} on an NVIDIA H100~NVL without Hopper-specific tuning). End-to-end across \textbf{Qwen2.5-7B-Instruct} (up to 128k with YaRN) and \textbf{Llama-3.1-8B-Instruct} (64k on RTX~5090, full native \textbf{128k} on H100~NVL), \method{} delivers up to \textbf{1.45$\times$} full-model decoding speedup while matching exact needle retrieval (3/3) down to \textbf{8.4\%--8.6\% KV bytes} ($11.6\times$--$11.9\times$ compression, opening as few as \textbf{0.5\%} P2P tokens). Critically, at 128k on Llama-3.1-8B, adding just $+1.0\%$--$1.2\%$ bytes of multipole far-field cuts KL divergence over hard pruning by \textbf{14.0$\times$--25.6$\times$} on RULER ($\text{KL}=0.0031$ at 8.6\% B, $99\%$ Top-1; $\text{KL}=0.0007$ at 19.5\% B, $100\%$ Top-1) and completely eliminates a $+1.39$ perplexity collapse on held-out 128k literary prose (\emph{Moby Dick}, $\text{PPL}=12.468$ vs.\ exact $12.491$ at $10.2\%$ B), outperforming Quest by \textbf{5.5$\times$--33$\times$} in KL divergence.
\end{abstract}

\section{Introduction}
\label{sec:intro}

Long-context Large Language Models (LLMs) such as Qwen2.5~\citep{qwen2025qwen25} and Llama~3.1~\citep{dubey2024llama3} routinely process context windows of 64k to 128k tokens and beyond. While quadratic prefill can be parallelized across compute-bound Tensor Cores~\citep{dao2022flashattention}, autoregressive token-by-token \emph{decoding} suffers from a fundamentally different bottleneck: at each generation step, every attention layer must stream the entire historical Key--Value (KV) cache of length $N$ from GPU memory to compute a single query output~\citep{dao2023flashdecoding}. Under Grouped-Query Attention (GQA)~\citep{ainslie2023gqa} with group size $G = H_q / H_{kv}$ (typically $G=4$ or $G=7$) and FP16/BF16 KV tensors, decoding performs $4 G N d$ floating-point operations while reading $4 N d$ bytes of KV cache, yielding an arithmetic intensity of strictly
\begin{equation}
  I_{\mathrm{decode}} = G \;\text{FLOP/Byte},
  \label{eq:ai_intro}
\end{equation}
independent of sequence length $N$ and head dimension $d$. On an NVIDIA RTX~5090 (1,792~GB/s GDDR7 peak bandwidth, $>200$~TFLOP/s FP16 Tensor Core throughput), the hardware compute ridge point exceeds $110$~FLOP/Byte~\citep{williams2009roofline}. Decoding attention is therefore $15\times$--$30\times$ below the compute roof: \emph{decode latency is strictly proportional to the number of KV bytes read from device memory}.

Existing training-free approaches reduce KV traffic by \emph{evicting} or \emph{pruning} unselected tokens. Sliding-window methods with attention sinks such as StreamingLLM~\citep{xiao2024streamingllm} achieve constant memory but discard all mid-context information, failing completely ($0\%$ recall) on long-range retrieval. Heavy-hitter eviction methods~\citep{zhang2023h2o,li2024snapkv} permanently drop tokens based on past queries, making them vulnerable to query distribution shifts. Query-aware page selection methods such as Quest~\citep{tang2024quest} preserve the full KV cache and dynamically select top-$k$ chronological pages using axis-aligned bounding boxes (AABBs), recovering sharp needle retrieval—yet they still \emph{zero out} the attention mass of all unselected pages. When attention is diffuse (long-range synthesis, natural literary prose) or when KV budgets are pushed toward extreme compression ($\sim 10\%$ of KV bytes), discarding 85--90\% of the context introduces substantial distributional distortion (KL divergence and perplexity spikes).

\paragraph{Key Insight: Attention as an $N$-Body Kernel.}
Softmax attention at decode step $t$ evaluates an $N$-body exponential potential over $N$ key--value ``particles'' $\{(\kvec_j, \vvec_j)\}_{j=1}^N$ queried at $\qtil = \mathbf{q}/\sqrt{d}$:
\begin{equation}
  \mathbf{o}(\qtil) = \frac{\sum_{j=1}^{N} \exp(\qtil^\top \kvec_j)\,\vvec_j}{\sum_{j=1}^{N} \exp(\qtil^\top \kvec_j)}.
  \label{eq:attn_nbody}
\end{equation}
In computational astrophysics and electrostatics, Barnes--Hut treecodes~\citep{barnes1986hierarchical} and high-order multipole methods~\citep{greengard1987fast} never discard distant particles; instead, they group geometrically coherent particles into cells and replace distant particle-to-particle (P2P) sums with \emph{multipole far-field expansions} (monopole, dipole, quadrupole) whose approximation order adapts continuously to each cell's estimated error contribution. Translating this paradigm to high-dimensional ($d=128$) post-RoPE KV caches during LLM decoding requires resolving three fundamental obstacles: (1)~deriving an accurate, low-rank far-field multipole operator (M2P) for the exponential softmax kernel without forming $d\times d$ covariances; (2)~replacing intractable high-dimensional spatial octrees with a metric clustering index and a query-adaptive opening criterion that protects rare ``needle'' outliers inside 64-token leaves without sorting or priority queues; and (3)~achieving near-peak GPU memory bandwidth despite irregular per-query evaluations.

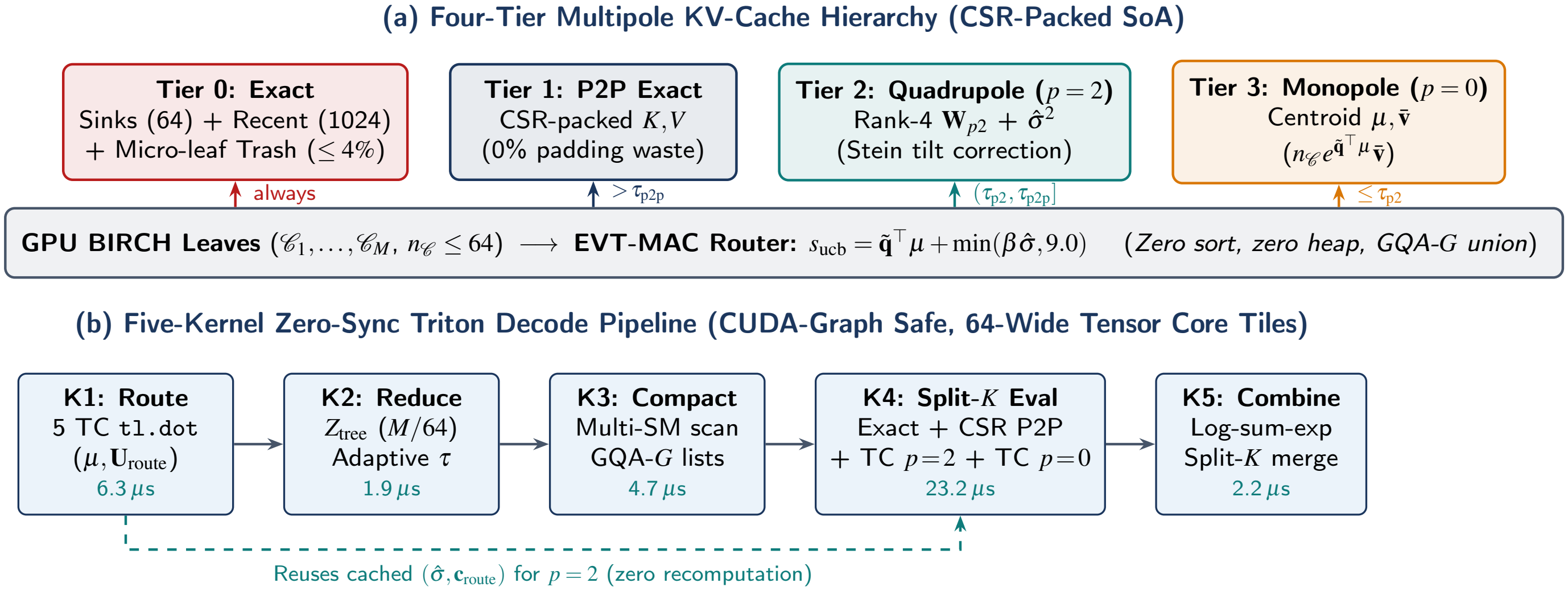
\begin{figure*}[t]
\centering
\resizebox{\textwidth}{!}{%
\begin{tikzpicture}[
    font=\sffamily\footnotesize,
    box/.style={draw=#1, fill=#1!10, rounded corners=3pt, thick, align=center, inner sep=5pt, minimum height=32pt},
    kbox/.style={draw=navy, fill=lightblue, rounded corners=2.5pt, semithick, align=center, inner sep=4.5pt, minimum height=34pt, minimum width=2.4cm},
    arr/.style={-{Stealth[length=5pt]}, thick, color=slatec},
]

\node[box=crimsonc, minimum width=3.5cm] (sink) {\textbf{Tier 0: Exact}\\Sinks (64) + Recent (1024)\\+ Micro-leaf Trash ($\le 4\%$)};
\node[box=navy, minimum width=3.2cm, right=0.45cm of sink] (p2p) {\textbf{Tier 1: P2P Exact}\\CSR-packed $K, V$\\(0\% padding waste)};
\node[box=tealc, minimum width=3.5cm, right=0.45cm of p2p] (p2) {\textbf{Tier 2: Quadrupole ($p=2$)}\\Rank-4 $\mathbf{W}_{p2}$ + $\hat{\sigma}^2$\\(Stein tilt correction)};
\node[box=amberc, minimum width=3.1cm, right=0.45cm of p2] (p0) {\textbf{Tier 3: Monopole ($p=0$)}\\Centroid $\muvec, \vbar$\\($n_{\mathcal{C}} e^{\qtil^\top\muvec}\vbar$)};

\path let \p1 = (sink.west), \p2 = (p0.east) in
  node[font=\sffamily\bfseries\small, color=navy] (titleL) at ({0.5*(\x1+\x2)}, 1.15)
  {(a) Four-Tier Multipole KV-Cache Hierarchy (CSR-Packed SoA)};

\path let \p1 = (sink.west), \p2 = (p0.east) in
  node[box=slatec, fill=slatec!8, minimum width={\x2-\x1}, minimum height=22pt] (birch) at ({0.5*(\x1+\x2)}, -1.35) {%
    \textbf{GPU BIRCH Leaves} ($\mathcal{C}_1,\dots,\mathcal{C}_M$, $n_{\mathcal{C}}\le 64$) $\;\longrightarrow\;$
    \textbf{EVT-MAC Router:} $s_{\mathrm{ucb}} = \qtil^\top\muvec + \min(\beta\hat{\sigma}, 9.0)$
    \quad (\emph{Zero sort, zero heap, GQA-$G$ union})
  };

\draw[arr, color=crimsonc] (birch.north -| sink) -- (sink.south) node[midway, right=2pt, font=\sffamily\scriptsize, color=crimsonc] {always};
\draw[arr, color=navy]     (birch.north -| p2p)  -- (p2p.south)  node[midway, right=2pt, font=\sffamily\scriptsize, color=navy] {$>\!\tau_{\mathrm{p2p}}$};
\draw[arr, color=tealc]    (birch.north -| p2)   -- (p2.south)   node[midway, right=2pt, font=\sffamily\scriptsize, color=tealc] {$(\tau_{\mathrm{p2}},\tau_{\mathrm{p2p}}]$};
\draw[arr, color=amberc]   (birch.north -| p0)   -- (p0.south)   node[midway, right=2pt, font=\sffamily\scriptsize, color=amberc] {$\le\!\tau_{\mathrm{p2}}$};

\node[kbox, below=1.05cm of birch.south west, anchor=north west, xshift=0.15cm] (k1) {\textbf{K1: Route}\\5 TC \texttt{tl.dot}\\($\muvec, \mathbf{U}_{\mathrm{route}}$)\\\textcolor{tealc}{\scriptsize 6.3\,$\mu$s}};
\node[kbox, right=0.55cm of k1] (k2) {\textbf{K2: Reduce}\\$Z_{\mathrm{tree}}$ ($M/64$)\\Adaptive $\tau$\\\textcolor{tealc}{\scriptsize 1.9\,$\mu$s}};
\node[kbox, right=0.55cm of k2] (k3) {\textbf{K3: Compact}\\Multi-SM scan\\GQA-$G$ lists\\\textcolor{tealc}{\scriptsize 4.7\,$\mu$s}};
\node[kbox, minimum width=3.0cm, right=0.55cm of k3] (k4) {\textbf{K4: Split-$K$ Eval}\\Exact + CSR P2P\\+ TC $p\!=\!2$ + TC $p\!=\!0$\\\textcolor{tealc}{\scriptsize 23.2\,$\mu$s}};
\node[kbox, minimum width=2.35cm, right=0.55cm of k4] (k5) {\textbf{K5: Combine}\\Log-sum-exp\\Split-$K$ merge\\\textcolor{tealc}{\scriptsize 2.2\,$\mu$s}};

\path let \p1 = (k1.west), \p2 = (k5.east), \p3 = (birch.south) in
  node[font=\sffamily\bfseries\small, color=navy] (titleB) at ({0.5*(\x1+\x2)}, {\y3 - 0.52cm})
  {(b) Five-Kernel Zero-Sync Triton Decode Pipeline (CUDA-Graph Safe, 64-Wide Tensor Core Tiles)};

\draw[arr] (k1) -- (k2);
\draw[arr] (k2) -- (k3);
\draw[arr] (k3) -- (k4);
\draw[arr] (k4) -- (k5);

\draw[arr, dashed, color=tealc] (k1.south) -- ++(0,-0.38) -| (k4.south)
    node[pos=0.25, below=1pt, font=\sffamily\scriptsize, color=tealc] {Reuses cached $(\hat{\sigma}, \mathbf{c}_{\mathrm{route}})$ for $p=2$ (zero recomputation)};

\end{tikzpicture}%
}
\caption{\textbf{Overview of \method{}.} (a)~Instead of hard token eviction, \method{} partitions the KV cache into four precision tiers routed by an Extreme-Value Multipole Acceptance Criterion (EVT-MAC) with GQA-group union. (b)~All five Triton kernels execute end-to-end on GPU without sorting, heaps, or host synchronization; timings shown are measured via CUDA Graph at $N=128\text{k}$, $B=1$ on an NVIDIA RTX~5090 (total $36.5\,\mu\text{s}$ vs.\ $181.1\,\mu\text{s}$ for cuDNN SDPA, $4.97\times$ speedup).}
\label{fig:architecture}
\end{figure*}

\paragraph{Contributions.}
We present \textbf{\method{}}, a complete, training-free, 100\% GPU-resident multipole treecode attention system (Figure~\ref{fig:architecture}) making four concrete contributions:
\begin{enumerate}
  \item \textbf{Spectral Quadrupole Far-Field Operators for Softmax Attention (Section~\ref{sec:math}):} Using Stein's identity under local Gaussian exponential tilting, we derive a closed-form rank-$r$ ($r=4$) quadrupole ($p=2$) far-field operator (M2P) that requires only $4$ vectors per cluster and reuses the exact projections already computed during routing, yielding a four-tier precision hierarchy (\emph{Exact} $\to$ \emph{P2P} $\to$ \emph{$p=2$} $\to$ \emph{$p=0$}).
  \item \textbf{Metric-Clustered GPU BIRCH \& Zero-Sort EVT-MAC Routing (Section~\ref{sec:method}):} We formulate an Extreme-Value Multipole Acceptance Criterion (EVT-MAC) calibrated to the Gaussian maximum of a 64-token leaf ($\beta=2.2$), coupled with GQA-group union routing and a scale-invariant, 100\% GPU multi-block BIRCH builder using matrix-free Cholesky-QR subspace iteration ($82.8\times$ faster than CPU; $2.53\,\mu\text{s}/\text{tok}$ online flush), and analyze why metric-clustered treecodes (P2M+M2P+P2P) outperform both octrees and full FMM (M2L) for single-query decoding.
  \item \textbf{Bandwidth-Optimal CSR-Packed Triton Engine (Section~\ref{sec:gpu}):} We eliminate the $3.4\times$ VRAM waste of fixed padded pages via a zero-padding CSR-packed Structure-of-Arrays (SoA) layout and five CUDA-Graph-safe fused Triton kernels using 64-wide Tensor Core tiles across all tiers, reaching \textbf{1,760~GB/s} (\textbf{98.2\%} of RTX~5090 GDDR7 peak) and \textbf{7.37$\times$} kernel speedup over cuDNN SDPA at 256k.
  \item \textbf{Cross-Architecture, Cross-GPU Long-Context Validation (Section~\ref{sec:experiments}):} Evaluated across both \textbf{RTX~5090} (Blackwell) and \textbf{H100~NVL} (Hopper, 96~GB) on \textbf{Qwen2.5-7B-Instruct} (32k--128k + YaRN) and \textbf{Llama-3.1-8B-Instruct} (64k and full native 128k), \methodhp{} achieves up to \textbf{1.45$\times$} full-model decoding speedup, $3/3$ needle recall down to \textbf{8.4\%--8.6\% KV bytes} ($11.6\times$--$11.9\times$ compression, $0.5\%$ P2P), and cuts KL by \textbf{9.2$\times$--25.6$\times$} over hard pruning and \textbf{5.5$\times$--33$\times$} over Quest, rescuing a $+1.39$ PPL collapse on held-out 128k literary prose (\emph{Moby Dick}).
\end{enumerate}

\section{Mathematical Foundations: Multipole Far-Field Operators for Softmax Attention}
\label{sec:math}

Let $\mathcal{C} \subset \{1,\dots,N\}$ denote a cluster (leaf) of $n = |\mathcal{C}|$ key--value pairs $\{(\kvec_j, \vvec_j)\}_{j \in \mathcal{C}}$ with $\kvec_j, \vvec_j \in \R^d$, and let $\qtil = \mathbf{q}/\sqrt{d} \in \R^d$ be a scaled decode query. The exact contribution of $\mathcal{C}$ to the attention denominator $Z$ and numerator $\mathbf{N}$ in~\eqref{eq:attn_nbody} is
\begin{equation}
  Z_{\mathcal{C}}(\qtil) = \sum_{j \in \mathcal{C}} e^{\qtil^\top \kvec_j}, \qquad
  \mathbf{N}_{\mathcal{C}}(\qtil) = \sum_{j \in \mathcal{C}} e^{\qtil^\top \kvec_j}\,\vvec_j.
\end{equation}
Define the leaf key centroid $\muvec = \frac{1}{n}\sum_{j \in \mathcal{C}} \kvec_j$, value centroid $\vbar = \frac{1}{n}\sum_{j \in \mathcal{C}} \vvec_j$, centered matrices $\Delta\mathbf{K} \in \R^{n \times d}$ ($\Delta\kvec_j = \kvec_j - \muvec$) and $\Delta\mathbf{V} \in \R^{n \times d}$ ($\Delta\vvec_j = \vvec_j - \vbar$), empirical key covariance $\Sig = \frac{1}{n}\Delta\mathbf{K}^\top \Delta\mathbf{K}$, and key--value cross-covariance $\Ckv = \frac{1}{n}\Delta\mathbf{K}^\top \Delta\mathbf{V}$. Factoring out the centroid logit $s_{\mu} = \qtil^\top \muvec$, we rewrite
\begin{equation}
  Z_{\mathcal{C}}(\qtil) = n\,e^{s_\mu}\,\E_{j \sim \mathcal{C}}\!\left[e^{\delta_j}\right], \quad
  \mathbf{N}_{\mathcal{C}}(\qtil) = n\,e^{s_\mu}\,\E_{j \sim \mathcal{C}}\!\left[e^{\delta_j}\vvec_j\right],
  \label{eq:factored_leaf}
\end{equation}
where $\delta_j = \qtil^\top \Delta\kvec_j$ has zero mean ($\E[\delta_j]=0$) and variance $\sigma_{\mathcal{C}}^2(\qtil) = \E[\delta_j^2] = \qtil^\top \Sig \qtil$.

\subsection{Monopole (\texorpdfstring{$p=0$}{p=0}) and Quadrupole (\texorpdfstring{$p=2$}{p=2}) Operators}

Setting $\delta_j \approx 0$ yields the \textbf{monopole ($p=0$)} approximation:
\begin{equation}
  Z_{\mathcal{C}}^{(0)} = n\,e^{s_\mu}, \qquad
  \mathbf{N}_{\mathcal{C}}^{(0)} = n\,e^{s_\mu}\,\vbar,
  \label{eq:p0}
\end{equation}
which costs only $2d$ elements per leaf (and only $d$ elements during value accumulation once $s_\mu$ is computed during routing). However, when intra-leaf dispersion $\sigma_{\mathcal{C}}(\qtil)$ is non-negligible, $p=0$ systematically underestimates $Z_{\mathcal{C}}$ by Jensen's inequality ($\E[e^\delta] \ge e^{\E[\delta]} = 1$) and ignores the correlation between higher-scoring keys and their corresponding values within the leaf.

\begin{theorem}[Gaussian Exponential-Tilting / Stein Quadrupole]
\label{thm:quadrupole}
Suppose within a locally coherent leaf $\mathcal{C}$, the centered keys follow $\Delta\kvec \sim \mathcal{N}(\mathbf{0}, \Sig)$ and values follow the linear-plus-noise model $\vvec = \vbar + \mathbf{A}^\top \Delta\kvec + \boldsymbol{\varepsilon}$ with $\E[\boldsymbol{\varepsilon} \mid \Delta\kvec] = \mathbf{0}$ and $\Ckv = \Sig \mathbf{A}$. Then for any query $\qtil \in \R^d$, the exact expectations in~\eqref{eq:factored_leaf} satisfy:
\begin{align}
  \log \E\!\left[e^{\qtil^\top \Delta\kvec}\right] &= \tfrac{1}{2}\,\qtil^\top \Sig \qtil = \tfrac{1}{2}\,\sigma_{\mathcal{C}}^2(\qtil), \label{eq:cumulant_z}\\
  \frac{\E\!\left[e^{\qtil^\top \Delta\kvec}\,\vvec\right]}{\E\!\left[e^{\qtil^\top \Delta\kvec}\right]} &= \vbar + \Ckv^\top \qtil. \label{eq:stein_v}
\end{align}
\end{theorem}

\begin{proof}
Equation~\eqref{eq:cumulant_z} is the moment generating function of $\delta = \qtil^\top\Delta\kvec \sim \mathcal{N}(0, \sigma_{\mathcal{C}}^2)$. For~\eqref{eq:stein_v}, completing the square shifts the tilted density $p_{\qtil}(\Delta\kvec) \propto e^{\qtil^\top\Delta\kvec}\,\mathcal{N}(\Delta\kvec;\mathbf{0},\Sig)$ to $\mathcal{N}(\Delta\kvec;\Sig\qtil,\Sig)$ (equivalently, Stein's lemma~\citep{stein1981estimation} gives $\E[e^{\qtil^\top\Delta\kvec}\Delta\kvec] = \Sig\qtil\,\E[e^{\qtil^\top\Delta\kvec}]$). Taking the conditional expectation of $\vvec$ under $p_{\qtil}$ yields $\vbar + \mathbf{A}^\top \Sig\qtil = \vbar + \Ckv^\top \qtil$.
\end{proof}

\begin{remark}[Finite-Sample Stability]
On finite empirical leaves ($n \le 64$), heavy-tailed queries can cause $\frac{1}{2}\sigma_{\mathcal{C}}^2$ to overshoot $\max_j \delta_j$. We therefore apply a smooth log-domain cap $b_{\max} = 1.5$ to the quadrupole variance boost:
\begin{equation}
  \log Z_{\mathcal{C}}^{(2)} = \log n + s_\mu + \min\!\left(\tfrac{1}{2}\hat{\sigma}_{\mathcal{C}}^2(\qtil),\; b_{\max}\right),
  \label{eq:p2_stable}
\end{equation}
while leaves with larger variance are automatically promoted to exact P2P by the opening criterion in Section~\ref{sec:mac}.
\end{remark}

\subsection{Rank-\texorpdfstring{$r$}{r} Spectral Compression \& Routing Reuse}
\label{sec:lowrank}

Storing full $d \times d$ matrices $\Sig$ and $\Ckv$ ($32\text{k}$ FP16 elements per leaf) would exceed the raw leaf KV size ($2 \times 64 \times 128 = 16\text{k}$ elements). Instead, because keys inside a geometrically tight BIRCH cluster lie on a low-dimensional local tangent subspace, we approximate $\Sig \approx \mathbf{U}\operatorname{diag}(\boldsymbol{\lambda})\mathbf{U}^\top$ using its top-$r$ orthonormal eigenvectors $\mathbf{U} \in \R^{d \times r}$ ($r=4$) and eigenvalues $\boldsymbol{\lambda} \in \R_+^r$, and project the cross-covariance onto the same basis:
\begin{equation}
  \mathbf{W}_{p2} = \frac{1}{n}\,\Delta\mathbf{V}^\top (\Delta\mathbf{K}\mathbf{U}) \in \R^{d \times r},
  \label{eq:wp2}
\end{equation}
so that $\Ckv^\top \qtil \approx \mathbf{W}_{p2}\,(\mathbf{U}^\top \qtil)$. Crucially, the projection vector $\mathbf{c} = \mathbf{U}^\top \qtil \in \R^r$ is \emph{already required during routing} to estimate leaf variance:
\begin{equation}
  \hat{\sigma}_{\mathcal{C}}^2(\qtil) = \sum_{k=1}^{r} \lambda_k c_k^2, \qquad
  \widehat{\Ckv^\top \qtil} = \sum_{k=1}^{r} c_k\,\mathbf{w}_{p2,k}.
  \label{eq:reuse}
\end{equation}
Caching $(\hat{\sigma}_{\mathcal{C}}, \mathbf{c})$ in SRAM/DRAM during the routing pass means the $p=2$ quadrupole evaluation reads \emph{zero key vectors}—only the $4$ columns of $\mathbf{W}_{p2}$ plus $\vbar$ ($5d$ elements total, a $25.6\times$ reduction over a 64-token leaf's $128d$ raw KV elements).

\subsection{Roofline Analysis of GQA Decode Attention}
\label{sec:roofline}

\begin{proposition}[GQA Decode Arithmetic Intensity]
For an attention head group of $G = H_q / H_{kv}$ queries sharing one KV head over $N_{\mathrm{eff}}$ fetched tokens in 2-byte FP16/BF16, exact attention performs $2G N_{\mathrm{eff}} d$ FLOPs for $QK^\top$ and $2G N_{\mathrm{eff}} d$ FLOPs for $PV$, while transferring $4 N_{\mathrm{eff}} d$ bytes of $(K,V)$, giving $I = G\;\text{FLOP/Byte}$. For $p=2$ with $r=4$, reading $(\vbar, \mathbf{W}_{p2})$ transfers $10d$ bytes per leaf while performing $10Gd$ FLOPs, preserving the same $I = G\;\text{FLOP/Byte}$ ratio.
\end{proposition}

Because modern GPUs exhibit FP16 Tensor Core ridge points above $110$~FLOP/Byte, \emph{every tier of \method{} is strictly memory-bandwidth bound}. Consequently, wall-clock speedup at long context scales directly with the inverse of the physical KV byte fraction:
\begin{equation}
  \beta_{\mathrm{KV}} = \frac{\overbrace{5 M}^{\text{Route}} + \overbrace{2 N_{\mathrm{ex}}}^{\text{Exact}} + \overbrace{2 N_{\mathrm{p2p}}}^{\text{P2P}} + \overbrace{5 M_{p2}}^{p=2} + \overbrace{M_{p0}}^{p=0}}{2 N},
  \label{eq:bytes_budget}
\end{equation}
where $M = M_{\mathrm{p2p}} + M_{p2} + M_{p0}$ is the number of BIRCH leaves and $N_{\mathrm{p2p}}$ is the exact (unpadded) token count in opened leaves. Equation~\eqref{eq:bytes_budget} directly guides our co-design: keeping $M \approx N/30$ bounds routing overhead to $5/(2\times 30) \approx 5\text{--}8\%$ of KV bytes while CSR packing eliminates padding waste in $N_{\mathrm{p2p}}$.

\section{Algorithm: GPU BIRCH Clustering \& Extreme-Value Treecode Routing}
\label{sec:method}

To turn the multipole operators of Section~\ref{sec:math} into a high-accuracy, training-free LLM attention engine, we must construct tight clusters over post-RoPE keys and route queries to the four precision tiers without losing rare high-score ``needle'' tokens.

\subsection{KV-Cache Partitioning and RoPE-Coherent Clustering}

Following standard observations on attention sinks~\citep{xiao2024streamingllm} and recency bias, we partition each KV head's prefix of length $N$ into: (i)~the first $N_{\mathrm{sink}}=64$ sink tokens and last $N_{\mathrm{rec}}=1024$ recent tokens (plus newly decoded tokens), which always reside in \textbf{Tier~0 (Exact)}; and (ii)~the middle context $\mathcal{M}$ of length $N_{\mathrm{mid}} = N - N_{\mathrm{sink}} - N_{\mathrm{rec}}$, indexed into BIRCH leaves~\citep{zhang1996birch} of capacity $n_{\max} = 64$.

\paragraph{Query-Weighted Anisotropic Metric.}
In Transformer heads, a small subset of RoPE channels carries disproportionate logit energy. Using only the last 16 prompt queries $\mathbf{Q}_{\mathrm{cal}}$ captured during prefill (strictly causal, zero test-token leakage), we compute a GQA-shared per-channel weight vector for each KV head $h$:
\begin{equation}
  w_c^{(h)} = \frac{1}{\sqrt{d}} \max_{g \in \mathcal{G}(h)} \frac{1}{16}\sum_{i=1}^{16} |q_{g,i,c}|, \qquad c \in \{1,\dots,d\}.
  \label{eq:qw}
\end{equation}
Taking the $\max$ across the $G$ sibling query heads (rather than the mean) prevents a specialized retrieval head from being diluted $G\times$ by diffuse sibling heads. Clustering operates on the scaled feature keys $\tilde{\kvec}_j = \mathbf{w}^{(h)} \odot \kvec_j$, so Euclidean distance $\|\tilde{\kvec}_i - \tilde{\kvec}_j\|_2$ directly bounds logit discrepancy.

\paragraph{Scale-Invariant Radius Calibration.}
A subtle pitfall arises when calibrating the BIRCH ball radius $r_{\max}$ across growing sequence lengths ($32\text{k} \to 128\text{k}$): uniformly subsampling $4096$ keys from $[1, N]$ dilutes local temporal density by $N/4096$, artificially inflating $r_{\max}$ because post-RoPE keys rotate smoothly with position~\citep{su2024roformer}. Instead, we calibrate $r_{\max}$ from the $k$-NN ($k=4$) distance median on a \emph{contiguous prefix} $\tilde{\mathbf{K}}_{1:4096}$, scaled by a single hyperparameter $r_{\mathrm{scale}}$ (default $1.35$). This makes leaf radii and cluster tightness strictly invariant to context length $N$.

\paragraph{Micro-Leaf Trash Sweep.}
Post-RoPE outliers (including rare needle tokens) often form isolated micro-leaves of size $n_{\mathcal{C}} < 4$. Rather than keeping thousands of tiny leaves that inflate routing cost $M$ in~\eqref{eq:bytes_budget}, we sweep micro-leaves ($n_{\mathcal{C}} < 4$) directly into Tier~0 (Exact), capped at $4\%$ of $N_{\mathrm{mid}}$ (prioritizing smallest leaves first). In practice, this absorbs $0.4\%$--$3.4\%$ of middle tokens while guaranteeing exact attention on isolated outlier keys.

\subsection{Extreme-Value Multipole Acceptance Criterion (EVT-MAC)}
\label{sec:mac}

A core weakness of centroid-based routing is \emph{mean dilution}: a 64-token leaf containing one needle token with logit $s_{\mu} + 5.0$ and 63 background tokens has a modest mean logit $s_\mu$ and would be left unopened by a naive criterion $n_{\mathcal{C}} e^{s_\mu} > \tau Z$.

By Gaussian extreme-value theory, the expected maximum of $n=64$ zero-mean variables with standard deviation $\hat{\sigma}_{\mathcal{C}}$ is $\Phi^{-1}(1 - 1/64)\,\hat{\sigma}_{\mathcal{C}} = 2.154\,\hat{\sigma}_{\mathcal{C}}$. We therefore define each leaf's Upper Confidence Bound (UCB) logit for query $g$:
\begin{equation}
  s_{\mathrm{ucb}}(g, \mathcal{C}) = \qtil_g^\top \muvec_{\mathcal{C}} + \min\!\left(\beta\,\hat{\sigma}_{\mathcal{C}}(\qtil_g),\; 9.0\right), \qquad \beta = 2.2.
  \label{eq:ucb}
\end{equation}
The cap $9.0$ prevents numerical overflow from ill-conditioned leaves while remaining large enough to admit genuine high-variance needle leaves (empirically $\hat{\sigma}_{\mathcal{C}} \in [3.4, 5.1]$ on RULER needles).

Using~\eqref{eq:ucb}, we compute the unified error-bounding partition function $Z_{\mathrm{tree}}(g) = \sum_{\mathcal{C}=1}^{M} n_{\mathcal{C}} \exp(s_{\mathrm{ucb}}(g,\mathcal{C}))$ and assign each leaf to its tier via a \textbf{zero-sort, zero-heap} threshold test:
\begin{align}
  \text{P2P:} &\; \exists\, g \in \mathcal{G}(h):\; n_{\mathcal{C}} e^{s_{\mathrm{ucb}}(g,\mathcal{C})} > \tau_{\mathrm{p2p}}(M)\,Z_{\mathrm{tree}}(g), \label{eq:mac_p2p}\\
  p=2\text{:} &\; \neg\text{P2P} \land \exists\, g \in \mathcal{G}(h):\; n_{\mathcal{C}} e^{s_{\mathrm{ucb}}(g,\mathcal{C})} > \tau_{\mathrm{p2}}(M)\,Z_{\mathrm{tree}}(g), \label{eq:mac_p2}\\
  p=0\text{:} &\; \text{otherwise}, \label{eq:mac_p0}
\end{align}
where $\tau_{\mathrm{p2}}(M) = \gamma\,\tau_{\mathrm{p2p}}(M)$ ($\gamma=0.25$) shares the \emph{exact same} denominator $Z_{\mathrm{tree}}$—crucially preventing distant low-mass leaves from flooding the $p=2$ tier. To maintain sub-linear P2P scaling as context grows from $32\text{k}$ to $256\text{k}$ without losing needles, we apply a smooth sub-linear adaptive threshold:
\begin{equation}
  \tau_{\mathrm{p2p}}(M) = \tau_0 \cdot \min\!\left(1,\; \left(\frac{M_{\mathrm{ref}}}{M}\right)^{\alpha}\right), \quad M_{\mathrm{ref}}=680,\; \alpha=0.75.
  \label{eq:adaptive_tau}
\end{equation}

\paragraph{GQA-Group Union Routing.}
Equations~\eqref{eq:mac_p2p}--\eqref{eq:mac_p2} take the logical union across all $G$ query heads sharing KV head $h$. While taking the union opens $2.2\times$--$3.6\times$ more leaves than a single query head in isolation, every fetched KV line is simultaneously multiplied by all $G$ queries inside a single Tensor Core tile, preserving $G\times$ memory-bandwidth amortization and avoiding divergent per-query gather paths.

\subsection{100\% GPU Multi-Block BIRCH Builder \& Online Flusher}
\label{sec:gpu_builder}

Building 112--256 BIRCH trees on CPU takes $>25\text{--}110\text{ s}$ and requires copying gigabytes of KV cache across PCIe. We instead design a four-phase \textbf{100\% GPU} builder operating in-place on prefill KV tensors (zero CPU copies), releasing each layer's raw exact cache immediately after packing:
\begin{enumerate}
  \item \textbf{Phase A (Chunked Tensor-Core Assignment):} Incoming tokens are processed in chunks of $4096$ against open leaves ($n_{\mathcal{C}} < 64$) via a single FP16 GEMM distance matrix. To enforce capacity $n_{\max}=64$ without atomic contention, tokens assigned to open leaves are sorted by target leaf ID (\texttt{argsort}), and segmented intra-leaf ranks are computed in parallel via \texttt{torch.cummax}; overflow tokens spill cleanly into Phase~B.
  \item \textbf{Phase B (Triton Ball-Cover Kernel):} Unassigned tokens are clustered in chronological order (preserving RoPE temporal coherence) by a fused Triton kernel (\texttt{BLOCK\_U=1024}, zero host sync) that dynamically opens new leaves whenever distance exceeds $r_{\max}$, followed by the $4\%$ micro-leaf trash sweep.
  \item \textbf{Phase C (Single-Pass CSR Packing):} One GPU radix sort permutes $(K, V)$ into contiguous leaf order \texttt{K\_packed}, \texttt{V\_packed} of shape $[N_{\mathrm{mid}}, d]$ with integer offsets \texttt{leaf\_start}—eliminating 100\% of intra-leaf padding.
  \item \textbf{Phase D (Matrix-Free Cholesky-QR Subspace P2M):} Computing leaf multipole eigenvectors (P2M) via cuSOLVER's \texttt{geqrf} on thousands of small $[M, d, 8]$ batches suffers severe launch latency ($53.5\text{ s}$ at 128k). We replace QR with two iterations of matrix-free batched subspace iteration orthogonalized via \textbf{Cholesky-QR} ($8\times 8$ Gram matrix \texttt{cholesky\_ex} + \texttt{solve\_triangular}) and $8\times 8$ Rayleigh--Ritz \texttt{eigh}, batched across all $H_{kv}$ heads simultaneously. This cuts 128k build time from $53.5\text{ s}$ to \textbf{4.53~s} ($7.7\%$ of prefill).
\end{enumerate}

\paragraph{Online Streaming Flush.}
During long autoregressive generation, newly decoded tokens accumulate in Tier~0 (Recent) until a batch of $F=1024$ tokens overflows, triggering an incremental GPU flush: only the $\sim 15$--$20\%$ of dirty leaves receiving new tokens recompute their local Cholesky-QR P2M moments ($2.59\text{ ms}$ per flush = $2.53\,\mu\text{s}/\text{tok}$, $44\times$ faster than CPU).

\subsection{Discussion: Metric-Clustered Multipole Treecode vs.\ Octree and Full FMM}
\label{sec:discussion_fmm}

From a classical $N$-body algorithmic standpoint, \method{} deliberately departs from both spatial octrees and full Fast Multipole Methods (FMM)~\citep{greengard1987fast} for three structural reasons specific to LLM decoding:
\begin{enumerate}
  \item \textbf{Treecode (P2M + M2P + P2P) vs.\ Full FMM (M2L):} A full FMM accelerates $N$-source to $M$-target ($M \sim N$) all-to-all interactions by factorizing well-separated cell-to-cell transfers through Multipole-to-Local (M2L) and Local-to-Local (L2L) operators, reducing $O(N\log N)$ to $O(N)$. In autoregressive decoding, however, each step evaluates $N$ historical KV sources against only \emph{one} target token (or $G \in \{4,7\}$ sibling queries under GQA). With $O(1)$ targets, there is no target tree and M2L factorization yields zero reuse. The exact algorithmic paradigm for decode attention is therefore a \textbf{high-order multipole treecode}~\citep{barnes1986hierarchical}: P2M builds leaf moments, M2P evaluates far-field $p=0/p=2$ expansions directly at the query, and P2P evaluates near-field leaves exactly. (Conversely, M2L transfers would naturally become relevant in $N$-vs-$M$ regimes such as long-context prefill or heavily batched speculative decoding.)
  \item \textbf{Metric Ball Clustering vs.\ Spatial Space Partitioning:} In $d=128$, regular spatial subdivisions such as $2^d$-octrees are intractable ($2^{128}$ children per node), and axis-aligned $k$-d trees split orthogonal to the dominant RoPE channel geometry. Because post-RoPE keys occupy a low-intrinsic-dimension manifold embedded in $\R^{128}$, bounded-radius BIRCH ball clustering~\citep{zhang1996birch} under the query-weighted metric~\eqref{eq:qw} tiles only the occupied data manifold—bridging metric clustering, search trees, and far-field multipole approximation.
  \item \textbf{Single-Level Tensor-Core Routing vs.\ Multi-Level GPU Traversal:} While our CPU prototype supports balanced multi-level BIRCH trees with M2M moment aggregation, on modern GPUs with $M \approx N/30 \in [1.5\text{k}, 6.2\text{k}]$ leaves (64k--256k context), a single-level dense Tensor-Core routing sweep takes only $6.3\,\mu\text{s}$ at 128k—faster and far more regular than pointer-chasing multi-level tree descents. Multi-level hierarchical traversal becomes advantageous on GPU once contexts exceed $\sim 512\text{k}$--$1\text{M}$ tokens, where $O(M)$ routing begins to dominate.
\end{enumerate}

\section{GPU System Design: CSR-Packed SoA \& Five-Kernel Triton Engine}
\label{sec:gpu}

Achieving near-peak memory bandwidth for irregular hierarchical tree attention on GPUs requires co-designing memory layout and kernel scheduling. We implement \method{} in Triton~\citep{tillet2019triton} as five fused, zero-synchronization kernels that are 100\% CUDA-Graph compatible (Figure~\ref{fig:architecture}b and Algorithm~\ref{alg:decode}).

\subsection{Zero-Padding CSR-Packed SoA Memory Layout}

A naive GPU layout allocating fixed $[H_{kv}, M_{\max}, 64, d]$ leaf pages wastes substantial memory because empirical BIRCH leaves average $\bar{n} \approx 18\text{--}33$ tokens ($3.4\times$ VRAM bloat, causing OOM at 128k on 32~GB GPUs). We eliminate padding entirely via a \textbf{Compressed Sparse Row (CSR)-packed Structure-of-Arrays (SoA)} container (\texttt{BirchLayerGpuIndex}):
\begin{itemize}
  \item \textbf{Contiguous Leaf Tokens:} \texttt{K\_packed}, \texttt{V\_packed} $\in \text{FP16}[N_{\mathrm{mid}}^{\mathrm{tot}}, d]$ store all middle tokens densely back-to-back, indexed by \texttt{leaf\_start} $\in \text{Int32}[H_{kv}, M_{\max}]$ and \texttt{leaf\_n} $\in \text{Int32}[H_{kv}, M_{\max}]$.
  \item \textbf{Factor-Major Spectral Tensors:} Routing eigenvectors \texttt{leaf\_U\_route} and quadrupole cross-moments \texttt{leaf\_W\_p2} are stored in \emph{factor-major} order $[H_{kv}, r, M_{\max}, d]$ ($r=4$). When a CTA loads a tile of $B_M=64$ leaves for factor $k \in \{0,1,2,3\}$, all $64 \times 128$ FP16 elements form a single contiguous 16~KB coalesced memory transaction, feeding Tensor Core \texttt{tl.dot} directly without strided gathers or register spills.
  \item \textbf{Pre-Allocated Exact Decode Ring:} Tier~0 (\texttt{K\_exact}, \texttt{V\_exact}) pre-allocates capacity for sinks, recent tokens, trash, and upcoming decode tokens, enabling $O(1)$ in-place token append with zero allocator overhead.
\end{itemize}
This CSR SoA representation reduces 64k Qwen2.5-7B total allocated VRAM (including 15.2~GB of BF16 model weights) from $30.6$~GB (padded pages) down to \textbf{20.3~GB}, fitting 128k Qwen2.5-7B in \textbf{24.9~GB} and 64k Llama-3.1-8B ($256$ KV heads) in \textbf{26.8--29.1~GB} on a single 32~GB RTX~5090.

\subsection{Five-Kernel Zero-Sync Decode Pipeline}

\begin{algorithm}[t]
\caption{Zero-Sync 5-Kernel GPU \methodhp{} Decode}
\label{alg:decode}
\begin{algorithmic}[1]
\Require Scaled query $\mathbf{Q} \in \text{FP16}[H_{kv}, G, d]$, CSR layer index $\mathcal{I}$
\State \textbf{K1 (\texttt{Route}):} Grid $(H_{kv}, \lceil M/64\rceil)$. Load $\mathbf{Q}$ directly into $[G_{\mathrm{pad}}, d]$ registers ($G_{\mathrm{pad}}=16$), scale by $1/\sqrt{d}$. Compute $s_\mu = \qtil\muvec^\top$ and $c_k = \qtil \mathbf{U}_k^\top$ ($k=0..3$) via 5 Tensor Core \texttt{tl.dot} GEMMs. Accumulate $\hat{\sigma}^2 = \sum_k \lambda_k c_k^2$, store $(\hat{\sigma}, \mathbf{c})$, and emit fused block $(m_{\mathrm{blk}}, z_{\mathrm{blk}})$.
\State \textbf{K2 (\texttt{Reduce}):} Grid $(H_{kv})$. Reduce $M/64$ block summaries ($\le 97$ floats) into exact $\log Z_{\mathrm{tree}}(g)$; compute adaptive thresholds $(\log\tau_{\mathrm{p2p}}, \log\tau_{\mathrm{p2}})$; zero counters.
\State \textbf{K3 (\texttt{Compact}):} Grid $(H_{kv}, \lceil M/256\rceil)$. Evaluate~\eqref{eq:mac_p2p}--\eqref{eq:mac_p0} across all $G$ sibling queries; compact disjoint leaf IDs into $(\texttt{p2p\_ids}, \texttt{p2\_ids}, \texttt{p0\_ids})$ via intra-block \texttt{tl.cumsum} + single \texttt{tl.atomic\_add} per tile.
\State \textbf{K4 (\texttt{SplitK}):} Grid $(H_{kv}, S)$ ($S \in \{16,32\}$). Each split updates online softmax $(m, \ell, \mathbf{o})$ over strided slices of:
\Statex \quad (i) Tier~0 Exact (\texttt{K\_exact}, \texttt{V\_exact}) via 64-tok TC tiles;
\Statex \quad (ii) Tier~1 CSR-packed P2P leaves via 64-tok TC tiles;
\Statex \quad (iii) Tier~2 Quadrupole $p=2$ in 64-leaf TC batches reusing cached $(\hat{\sigma}, \mathbf{c})$ and factor-major $\mathbf{W}_{p2}$;
\Statex \quad (iv) Tier~3 Monopole $p=0$ in 64-leaf TC batches reading $\vbar$.
\State \textbf{K5 (\texttt{Combine}):} Grid $(H_{kv}, G)$. Branchless vectorized log-sum-exp reduction across $S$ splits into pre-allocated output buffer.
\end{algorithmic}
\end{algorithm}

Three micro-architectural optimizations proved essential to climb from an initial $247$~GB/s prototype to \textbf{1,760~GB/s (98.2\% GDDR7 peak)}:
\begin{enumerate}
  \item \textbf{Batched 64-Leaf Tensor-Core $p=2$ \& Routing Cache Reuse:} Early scalar leaf-by-leaf $p=2$ loops suffered register spilling and poor memory coalescing. By caching $(\hat{\sigma}, \mathbf{c})$ in K1 and batching 64 $p=2$ leaves per Tensor Core \texttt{tl.dot} in K4 over factor-major $\mathbf{W}_{p2}$, $p=2$ reaches full memory-line utilization and adds $<1.5\,\mu\text{s}$ over \methoddrop{}.
  \item \textbf{Fused Block Reduction \& Multi-SM Parallel Compaction:} Rather than launching serial compaction across only $H_{kv}=4$ CTAs (leaving 166 of 170 RTX~5090 SMs idle), K1 fuses per-tile $(m_{\mathrm{blk}}, z_{\mathrm{blk}})$ reductions, K2 reduces only $M/64$ scalars in $1.9\,\mu\text{s}$, and K3 spreads compaction across $H_{kv}\times \lceil M/256\rceil$ CTAs using lock-free block \texttt{tl.cumsum} with a single atomic reservation per 256-leaf tile ($4.7\,\mu\text{s}$ at 128k).
  \item \textbf{FlashDecoding Split-$K$ across All Four Tiers:} At $B=1$, $H_{kv}\in\{4,8\}$ underutilizes a 170-SM GPU. Partitioning all four tiers across $S=32$ (Qwen2.5) or $S=16$ (Llama-3.1) splits launches 128 CTAs in parallel, saturating GDDR7 channels while maintaining exact numerical stability via online log-sum-exp~\citep{dao2023flashdecoding}.
\end{enumerate}

\section{Experimental Evaluation}
\label{sec:experiments}

We evaluate \method{} across two NVIDIA GPU generations: (1)~an \textbf{NVIDIA RTX~5090} (Blackwell \texttt{sm\_120}, 170~SMs, 33.7~GB / 31.35~GiB usable GDDR7, 1,792~GB/s peak, PyTorch~2.15 + CUDA~13.2 + Triton~3.9), and (2)~an \textbf{NVIDIA H100~NVL} (Hopper \texttt{sm\_90}, 132~SMs, 96~GB HBM3, 3,900~GB/s peak, PyTorch~2.11 + CUDA~12.8), which unlocks full \textbf{128k-token evaluation of Llama-3.1-8B-Instruct} ($37.3$--$41.6$~GB VRAM, impossible on 32~GB GPUs). We benchmark: (i)~isolated CUDA-Graph kernel scaling up to 256k context, (ii)~GPU BIRCH construction and online flush micro-benchmarks, (iii)~end-to-end long-context retrieval and synthesis on \textbf{Qwen2.5-7B-Instruct}~\citep{qwen2025qwen25} (GQA$\times 7$, official YaRN~\citep{peng2024yarn} up to 128k) and \textbf{Llama-3.1-8B-Instruct}~\citep{dubey2024llama3} (GQA$\times 4$, native 128k Llama3 RoPE at 64k and 128k), and (iv)~held-out real-prose language modeling on \emph{Moby Dick} (Project Gutenberg / PG-19~\citep{rae2020pg19}) at 64k and 128k.

\paragraph{Baselines \& Fair Evaluation Protocol.}
We compare against: (1)~\textbf{Exact} (PyTorch native cuDNN SDPA in BF16), (2)~\textbf{StreamingLLM}~\citep{xiao2024streamingllm} (attention sinks + recent window), (3)~\textbf{Quest}~\citep{tang2024quest} (exact chronological 64-token AABB page scoring $\mathbf{q}^+\kvec_{\max}^\top + \mathbf{q}^-\kvec_{\min}^\top$ selecting top-$k$ pages at matched KV byte budget), and (4)~\textbf{\methoddrop{}} (our identical BIRCH tree and EVT-MAC P2P openings, but \emph{discarding} all far-field $p=2/p=0$ leaves—providing a strict controlled ablation of the multipole far-field contribution). Because our GPU Quest baseline is implemented in PyTorch on zero-copy views of the exact KV cache (without a custom fused CUDA kernel), we compare Quest strictly on \textbf{quality per physical KV byte read}, while benchmarking wall-clock latency directly against hardware-optimized \textbf{cuDNN SDPA}. To eliminate autoregressive index-shift bias, we report rigorous \textbf{teacher-forced (TF)} perplexity (PPL), forward KL divergence $\mathrm{KL}(P_{\mathrm{exact}} \,\|\, P_{\mathrm{mode}})$, and Top-1/Top-5 token agreement against exact attention alongside free autoregressive needle retrieval.

\subsection{Isolated GPU Kernel Scaling \& Roofline Saturation}

\begin{figure*}[t]
\centering
\begin{subfigure}[b]{0.49\textwidth}
\centering
\begin{tikzpicture}
\begin{axis}[
    width=\textwidth,
    height=4.7cm,
    xlabel={Context Length $N$ (tokens)},
    ylabel={Kernel Latency ($\mu$s, log scale)},
    ymode=log,
    xtick={1,2,3,4},
    xticklabels={32k, 64k, 128k, 256k},
    ymin=20, ymax=500,
    grid=both,
    grid style={line width=.2pt, draw=gray!25},
    legend pos=north west,
    legend style={font=\scriptsize, fill=white, fill opacity=0.88, draw=gray!40},
    label style={font=\footnotesize},
    tick label style={font=\footnotesize},
    mark size=2.3pt,
]
\addplot[color=crimsonc, mark=square*, thick, dashed] coordinates {
    (1, 46.1) (2, 98.6) (3, 181.1) (4, 355.5)
};
\addlegendentry{PyTorch cuDNN SDPA ($B=1$)}

\addplot[color=navy, mark=*, very thick] coordinates {
    (1, 29.1) (2, 32.0) (3, 36.5) (4, 48.2)
};
\addlegendentry{\methodhp{} Triton ($B=1$)}

\node[font=\scriptsize\bfseries, color=navy, below] at (axis cs:1,27.0) {1.59$\times$};
\node[font=\scriptsize\bfseries, color=navy, below] at (axis cs:2,29.5) {3.09$\times$};
\node[font=\scriptsize\bfseries, color=navy, below] at (axis cs:3,33.5) {4.97$\times$};
\node[font=\scriptsize\bfseries, color=navy, below] at (axis cs:4,44.0) {7.37$\times$};
\end{axis}
\end{tikzpicture}
\caption{CUDA-Graph kernel latency vs.\ context length ($H_{\text{kv}}=4, G=7$).}
\end{subfigure}
\hfill
\begin{subfigure}[b]{0.49\textwidth}
\centering
\begin{tikzpicture}
\begin{axis}[
    width=\textwidth,
    height=4.7cm,
    ybar=2pt,
    bar width=11pt,
    xlabel={Context Length $N$ ($B=1$)},
    ylabel={Effective Bandwidth (GB/s)},
    xtick={1,2,3,4},
    xticklabels={32k, 64k, 128k, 256k},
    ymin=0, ymax=2050,
    enlarge x limits=0.18,
    grid=major,
    grid style={line width=.2pt, draw=gray!25},
    legend pos=south east,
    legend style={font=\scriptsize, fill=white, fill opacity=0.9, draw=gray!40},
    label style={font=\footnotesize},
    tick label style={font=\footnotesize},
    nodes near coords,
    every node near coord/.append style={font=\tiny, rotate=0, anchor=south},
]
\addplot[fill=crimsonc!35, draw=crimsonc] coordinates {
    (1, 1456) (2, 1361) (3, 1482) (4, 1510)
};
\addlegendentry{cuDNN SDPA}

\addplot[fill=tealc!70, draw=navy] coordinates {
    (1, 813) (2, 1137) (3, 1552) (4, 1760)
};
\addlegendentry{\methodhp{} (CSR SoA)}

\draw[dashed, thick, color=amberc] (axis cs:0.45,1792) -- (axis cs:4.55,1792);
\node[font=\scriptsize\bfseries, color=amberc, above right] at (axis cs:0.55,1800) {RTX 5090 GDDR7 Peak (1,792 GB/s)};
\end{axis}
\end{tikzpicture}
\caption{Effective GDDR7 memory bandwidth utilization.}
\end{subfigure}
\caption{\textbf{Isolated GPU decode kernel scaling on NVIDIA RTX~5090 (CUDA-Graph timed, zero Python overhead).} (a)~\methodhp{} exhibits sub-linear latency growth ($29.1 \to 48.2\,\mu\text{s}$ across an $8\times$ sequence expansion from 32k to 256k), reaching \textbf{7.37$\times$} speedup over PyTorch cuDNN SDPA at 256k. (b)~Our CSR-packed SoA layout with 64-wide Tensor Core tiles saturates \textbf{1,760~GB/s} (\textbf{98.2\%} of GDDR7 peak) at 256k, exceeding cuDNN SDPA's bandwidth efficiency (1,510~GB/s).}
\label{fig:gpu_scaling}
\end{figure*}

Table~\ref{tab:gpu_kernel} and Figure~\ref{fig:gpu_scaling} report apples-to-apples CUDA-Graph decode timings (zero Python launch overhead) for one full Qwen2.5-7B attention layer ($H_{kv}=4, G=7, d=128$). On five real 32k Qwen2.5-7B layers (L0, L7, L14, L21, L27), \methodhp{} beats cuDNN SDPA on \emph{every} layer ($28.4$--$44.3\,\mu\text{s}$ vs.\ $46.0\,\mu\text{s}$, $1.04\times$--$1.62\times$) while maintaining $0.0089$--$0.0760$ relative $L_2$ error ($1.7\times$--$3.5\times$ lower than \methoddrop{}). Across context lengths from 32k to 256k ($B=1$), SDPA scales linearly ($46.1 \to 355.5\,\mu\text{s}$), whereas \methodhp{} grows sub-linearly ($29.1 \to 48.2\,\mu\text{s}$), achieving \textbf{1.59$\times$} (32k), \textbf{3.09$\times$} (64k), \textbf{4.97$\times$} (128k), and \textbf{7.37$\times$} (256k) speedup. At 256k, \methodhp{} sustains \textbf{1,760~GB/s} (\textbf{98.2\%} of RTX~5090 GDDR7 peak), surpassing cuDNN SDPA's bandwidth efficiency (1,510~GB/s). At $B=4$, speedup reaches \textbf{3.02$\times$} (32k) and \textbf{3.96$\times$} (128k).

\begin{table}[t]
\centering
\caption{\textbf{CUDA-Graph decode kernel scaling on RTX~5090 (\texttt{sm\_120}) and H100~NVL (\texttt{sm\_90})} ($H_{kv}=4, G=7, d=128$) vs.\ PyTorch cuDNN SDPA (zero Hopper-specific retuning).}
\label{tab:gpu_kernel}
\setlength{\tabcolsep}{2.8pt}
\scriptsize
\begin{tabular}{@{}lrrrrrrr@{}}
\toprule
GPU & $B$ & $N$ & KV B\% & SDPA ($\mu$s) & Tree ($\mu$s) & Speedup & Tree GB/s \\
\midrule
RTX 5090 & 1 & 32k  & 35.2\% &  46.1 & 29.1 & \textbf{1.59$\times$} &   813 \\
RTX 5090 & 1 & 64k  & 27.1\% &  98.6 & 32.0 & \textbf{3.09$\times$} & 1,137 \\
RTX 5090 & 1 & 128k & 21.1\% & 181.1 & 36.5 & \textbf{4.97$\times$} & 1,552 \\
RTX 5090 & 1 & 256k & 15.8\% & 355.5 & 48.2 & \textbf{7.37$\times$} & \textbf{1,760} \\
RTX 5090 & 4 & 32k  & 35.8\% & 171.6 &  56.8 & \textbf{3.02$\times$} & 1,694 \\
RTX 5090 & 4 & 128k & 20.5\% & 653.7 & 165.0 & \textbf{3.96$\times$} & 1,336 \\
\midrule
H100 NVL & 1 & 128k & 16.5\% &  83.7 & 66.1 & \textbf{1.27$\times$} &   671 \\
H100 NVL & 1 & 256k & 13.4\% & 174.1 & 90.2 & \textbf{1.93$\times$} &   800 \\
H100 NVL & 4 & 64k  & 21.8\% & 169.4 & 116.0 & \textbf{1.46$\times$} & 1,007 \\
H100 NVL & 4 & 128k & 17.1\% & 327.1 & 163.7 & \textbf{2.00$\times$} & 1,124 \\
\bottomrule
\end{tabular}
\end{table}

\paragraph{GPU Tree Build \& Online Flush Cost.}
Benchmarked on 20 real Qwen2.5-7B 32k KV heads, our 100\% GPU Cholesky-QR builder reduces construction time from $25.13$~s (single-thread CPU) to \textbf{0.30~s} (\textbf{82.8$\times$} speedup) on RTX~5090—and from $53.83$~s to \textbf{0.43~s} (\textbf{124.1$\times$} speedup) on H100~NVL—while improving mean relative $L_2$ error ($0.0341 \to 0.0283$). Online streaming ($16\text{k} \to 32\text{k}$, flush size $F=1024$) requires only \textbf{2.59~ms} per flush on RTX~5090 (\textbf{2.53\,$\mu$s/tok}, $44\times$ faster than CPU; $3.89$~ms on H100~NVL) and achieves $0.0246$--$0.0249$ mean $L_2$. End-to-end at 128k on Qwen2.5-7B, building all 112 GPU trees takes \textbf{4.53~s}—only \textbf{7.7\%} of the 58.9~s BF16 prefill.

\subsection{End-to-End Multi-Architecture LLM Benchmarks}

\begin{table*}[t]
\centering
\caption{\textbf{End-to-end long-context LLM evaluation on RTX~5090 (BF16, $B=1$, 100\% GPU build \& Triton decode).} RULER-style multi-needle retrieval (3 needles at 15\%, 45\%, 75\% depth) + global synthesis. All hyperparameters are shared unchanged between Qwen2.5-7B (GQA$\times 7$, YaRN) and Llama-3.1-8B (GQA$\times 4$, native 128k) at standard ($\sim 20\%$) and extreme ($\sim 8$--$11\%$) compression.}
\label{tab:e2e_main}
\setlength{\tabcolsep}{4.5pt}
\footnotesize
\begin{tabular}{@{}llrrrrrrrr@{}}
\toprule
Model & Context / Config & Method & ms/tok & tok/s & KV B\% & Needles & TF PPL & \textbf{TF KL} & \textbf{TF Top-1} \\
\midrule
\multirow{3}{*}{Qwen2.5-7B} & \multirow{3}{*}{\shortstack[l]{32k Online\\(16k$\to$32k, 17.9 GB)}}
  & Exact (SDPA)     & 14.8 & 67.5 & 100.0\% & 3/3 & 1.153 & 0.0000 & 100.0\% \\
& & \methoddrop{}    & 17.5 & 57.1 &  30.6\% & 3/3 & 1.153 & 0.0013 & 100.0\% \\
& & \textbf{\methodhp{}} & 17.5 & 57.1 & 33.7\% & \textbf{3/3} & \textbf{1.150} & \textbf{0.0009} & \textbf{100.0\%} \\
\midrule
\multirow{5}{*}{\shortstack[l]{Qwen2.5-7B\\+ YaRN}} & \multirow{5}{*}{\shortstack[l]{64k Standard\\(build 2.66s, 20.3 GB)}}
  & Exact (SDPA)     & 18.3 & 54.8 & 100.0\% & 3/3 & 1.156 & 0.0000 & 100.0\% \\
& & StreamingLLM     & 14.0 & 71.5 &  21.0\% & 0/3 & 3.389 & 1.0681 &  72.0\% \\
& & Quest            & 32.5$^\dagger$ & 30.8 &  21.0\% & 3/3 & 1.167 & 0.0048 &  98.0\% \\
& & \methoddrop{}    & 17.6 & 56.7 &  20.9\% & 3/3 & 1.159 & 0.0021 &  97.0\% \\
& & \textbf{\methodhp{}} & \textbf{17.5} & \textbf{57.0} & 23.4\% & \textbf{3/3} & \textbf{1.151} & \textbf{0.0009} & \textbf{99.0\%} \\
\midrule
\multirow{5}{*}{\shortstack[l]{Qwen2.5-7B\\+ YaRN}} & \multirow{5}{*}{\shortstack[l]{128k Standard\\(build 4.53s, 24.9 GB)}}
  & Exact (SDPA)     & 26.1 & 38.3 & 100.0\% & 3/3 & 1.043 & 0.0000 & 100.0\% \\
& & StreamingLLM     & 15.8 & 63.1 &  20.0\% & 0/3 & 5.044 & 1.5817 &  65.6\% \\
& & Quest            & 50.5$^\dagger$ & 19.8 &  20.0\% & 3/3 & 1.048 & 0.0020 & 100.0\% \\
& & \methoddrop{}    & 17.9 & 55.7 &  17.5\% & 3/3 & 1.049 & 0.0012 & 100.0\% \\
& & \textbf{\methodhp{}} & \textbf{18.0} & \textbf{55.7} & \textbf{19.4\%} & \textbf{3/3} & \textbf{1.041} & \textbf{0.0007} & \textbf{100.0\%} \\
\midrule
\multirow{5}{*}{\shortstack[l]{Qwen2.5-7B\\+ YaRN}} & \multirow{5}{*}{\shortstack[l]{128k Extreme\\($r_{\mathrm{sc}}\!=\!1.55$, 24.0 GB)}}
  & Exact (SDPA)     & 26.1 & 38.4 & 100.0\% & 3/3 & 1.043 & 0.0000 & 100.0\% \\
& & StreamingLLM     & 14.0 & 71.7 &  11.0\% & 0/3 & 5.098 & 1.5918 &  64.1\% \\
& & Quest            & 33.3$^\dagger$ & 30.0 &  11.0\% & 3/3 & 1.051 & 0.0053 & 100.0\% \\
& & \methoddrop{}    & \textbf{17.7} & \textbf{56.4} & \textbf{7.4\%} & 3/3 & 1.046 & 0.0048 & 100.0\% \\
& & \textbf{\methodhp{}} & 18.0 & 55.5 & \textbf{8.4\%} & \textbf{3/3} & \textbf{1.036} & \textbf{0.0046} & \textbf{100.0\%} \\
\midrule
\multirow{5}{*}{\shortstack[l]{Llama-3.1-8B\\(native 128k)}} & \multirow{5}{*}{\shortstack[l]{64k Standard\\(build 7.40s, 29.1 GB)}}
  & Exact (SDPA)     & 28.2 & 35.5 & 100.0\% & 3/3 & 1.353 & 0.0000 & 100.0\% \\
& & StreamingLLM     & 16.9 & 59.1 &  20.0\% & 0/3 & 2.885 & 0.7662 &  82.0\% \\
& & Quest            & 49.6$^\dagger$ & 20.2 &  20.0\% & 3/3 & 1.361 & 0.0198 &  97.0\% \\
& & \methoddrop{}    & 20.6$^*$ & 48.5 & 20.7\% & 3/3 & 1.378 & 0.0100 &  96.0\% \\
& & \textbf{\methodhp{}} & \textbf{19.6} & \textbf{51.0} & 23.5\% & \textbf{3/3} & \textbf{1.359} & \textbf{0.0006} & \textbf{99.0\%} \\
\midrule
\multirow{5}{*}{\shortstack[l]{Llama-3.1-8B\\(64k, 5090)}} & \multirow{5}{*}{\shortstack[l]{64k Extreme\\($r_{\mathrm{sc}}\!=\!1.60$, 26.8 GB)}}
  & Exact (SDPA)     & 28.2 & 35.5 & 100.0\% & 3/3 & 1.353 & 0.0000 & 100.0\% \\
& & StreamingLLM     & 15.4 & 64.8 &  14.0\% & 0/3 & 2.890 & 0.7742 &  82.0\% \\
& & Quest            & 49.9$^\dagger$ & 20.0 &  14.0\% & 3/3 & 1.371 & 0.0313 &  94.0\% \\
& & \methoddrop{}    & 19.5 & 51.4 &  \textbf{9.3\%} & 3/3 & 1.448 & 0.0522 &  90.0\% \\
& & \textbf{\methodhp{}} & \textbf{19.4} & \textbf{51.5} & \textbf{10.5\%} & \textbf{3/3} & \textbf{1.357} & \textbf{0.0057} & \textbf{96.0\%} \\
\midrule
\multirow{5}{*}{\shortstack[l]{Llama-3.1-8B\\(128k, H100)}} & \multirow{5}{*}{\shortstack[l]{128k Standard\\(build 18.3s, 41.6 GB)}}
  & Exact (SDPA)     & ---$^\ddagger$ & --- & 100.0\% & 3/3 & 1.280 & 0.0000 & 100.0\% \\
& & StreamingLLM     & ---$^\ddagger$ & --- &  20.0\% & 0/3 & 2.898 & 0.7810 &  82.0\% \\
& & Quest            & 78.4$^\dagger$ & 12.8 & 20.0\% & 3/3 & 1.317 & 0.0092 &  97.0\% \\
& & \methoddrop{}    & 33.8$^*$ & 29.6 & \textbf{17.1\%} & 3/3 & 1.315 & 0.0179 &  99.0\% \\
& & \textbf{\methodhp{}} & \textbf{35.2} & \textbf{28.4} & \textbf{19.5\%} & \textbf{3/3} & \textbf{1.283} & \textbf{0.0007} & \textbf{100.0\%} \\
\midrule
\multirow{5}{*}{\shortstack[l]{Llama-3.1-8B\\(128k, H100)}} & \multirow{5}{*}{\shortstack[l]{128k Extreme\\($r_{\mathrm{sc}}\!=\!1.60$, 37.3 GB)}}
  & Exact (SDPA)     & ---$^\ddagger$ & --- & 100.0\% & 3/3 & 1.281 & 0.0000 & 100.0\% \\
& & StreamingLLM     & ---$^\ddagger$ & --- &  12.0\% & 0/3 & 3.058 & 0.8244 &  81.0\% \\
& & Quest            & 78.9$^\dagger$ & 12.7 & 12.0\% & 3/3 & 1.347 & 0.0204 &  95.0\% \\
& & \methoddrop{}    & 33.0 & 30.3 &  \textbf{7.6\%} & 3/3 & 1.389 & 0.0435 &  96.0\% \\
& & \textbf{\methodhp{}} & \textbf{32.9} & \textbf{30.4} &  \textbf{8.6\%} & \textbf{3/3} & \textbf{1.288} & \textbf{0.0031} & \textbf{99.0\%} \\
\bottomrule
\multicolumn{10}{@{}p{0.98\textwidth}@{}}{\scriptsize $^\dagger$Pure-PyTorch Quest baseline (compared on quality-per-KV-byte). $^*$Steady-state TF latency for \methoddrop{}. $^\ddagger$Omitted on H100 due to PyTorch~2.11 cuDNN~9 per-step dynamic-length autotuning ($\sim 310\text{ ms/tok}$); isolated H100 speedups are reported via CUDA Graphs in Table~\ref{tab:gpu_kernel}.}
\end{tabular}
\end{table*}

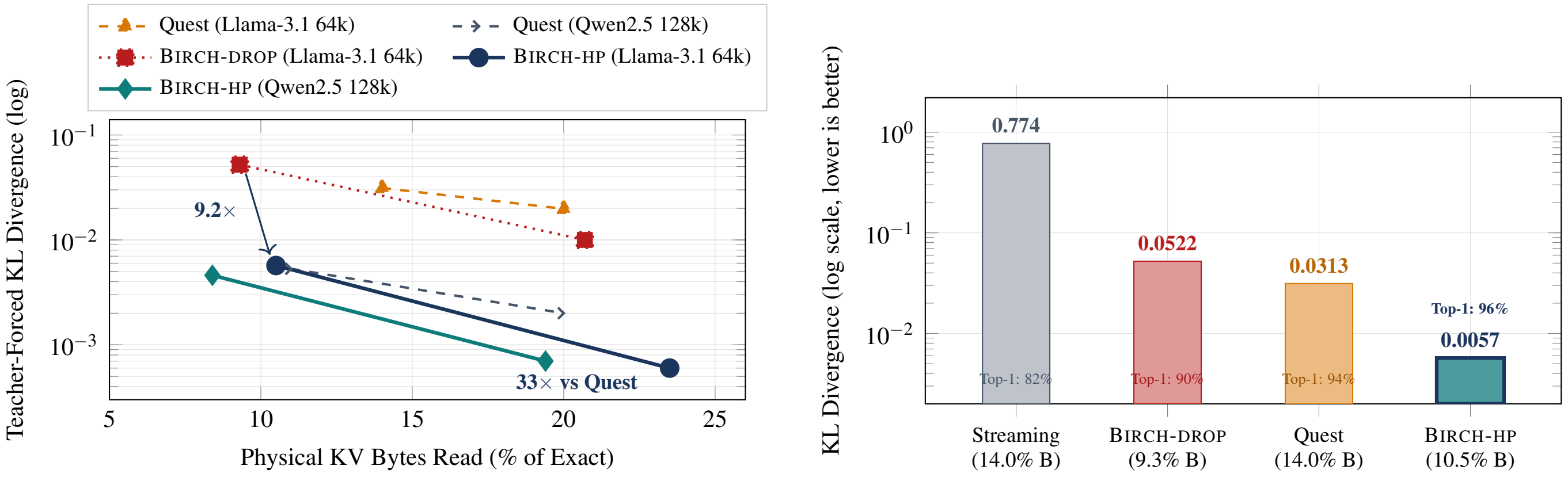
\begin{figure*}[t]
\centering
\begin{subfigure}[b]{0.49\textwidth}
\centering
\begin{tikzpicture}
\begin{axis}[
    width=\textwidth,
    height=4.8cm,
    xlabel={Physical KV Bytes Read (\% of Exact)},
    ylabel={Teacher-Forced KL Divergence (log)},
    ymode=log,
    xmin=5, xmax=26,
    ymin=0.0003, ymax=0.14,
    grid=both,
    grid style={line width=.2pt, draw=gray!25},
    legend style={
        at={(0.5,1.03)},
        anchor=south,
        legend columns=2,
        font=\scriptsize,
        fill=white,
        draw=gray!40,
        cells={anchor=west},
        /tikz/every even column/.append style={column sep=0.25cm},
    },
    label style={font=\footnotesize},
    tick label style={font=\footnotesize},
    mark size=2.6pt,
]
\addplot[color=amberc, mark=triangle*, thick, dashed] coordinates {
    (14.0, 0.0313) (20.0, 0.0198)
};
\addlegendentry{Quest (Llama-3.1 64k)}

\addplot[color=slatec, mark=x, thick, dashed] coordinates {
    (11.0, 0.0053) (20.0, 0.0020)
};
\addlegendentry{Quest (Qwen2.5 128k)}

\addplot[color=crimsonc, mark=square*, thick, dotted] coordinates {
    (9.3, 0.0522) (20.7, 0.0100)
};
\addlegendentry{\methoddrop{} (Llama-3.1 64k)}

\addplot[color=navy, mark=*, very thick] coordinates {
    (10.5, 0.0057) (23.5, 0.0006)
};
\addlegendentry{\methodhp{} (Llama-3.1 64k)}

\addplot[color=tealc, mark=diamond*, very thick] coordinates {
    (8.4, 0.0046) (19.4, 0.0007)
};
\addlegendentry{\methodhp{} (Qwen2.5 128k)}

\draw[->, semithick, color=navy] (axis cs:9.5,0.043) -- (axis cs:10.3,0.0072);
\node[font=\scriptsize\bfseries, color=navy, anchor=east] at (axis cs:9.6,0.019) {9.2$\times$};
\node[font=\scriptsize\bfseries, color=navy, anchor=east] at (axis cs:22.8,0.00043) {33$\times$ vs Quest};
\end{axis}
\end{tikzpicture}
\caption{KL divergence vs.\ physical KV bytes (Pareto frontier).}
\end{subfigure}
\hfill
\begin{subfigure}[b]{0.49\textwidth}
\centering
\begin{tikzpicture}
\begin{axis}[
    width=\textwidth,
    height=5.1cm,
    ybar=0pt,
    bar shift=0pt,
    bar width=22pt,
    ylabel={KL Divergence (log scale, lower is better)},
    ymode=log,
    log origin=infty,
    xtick={1,2,3,4},
    xticklabels={Streaming\\(14.0\% B), \methoddrop{}\\(9.3\% B), Quest\\(14.0\% B), \methodhp{}\\(10.5\% B)},
    xticklabel style={align=center, font=\scriptsize},
    ymin=0.002, ymax=2.2,
    enlarge x limits=0.20,
    grid=major,
    grid style={line width=.2pt, draw=gray!25},
    label style={font=\footnotesize},
    tick label style={font=\footnotesize},
]
\addplot[fill=slatec!35, draw=slatec] coordinates {(1, 0.7742)};
\addplot[fill=crimsonc!45, draw=crimsonc] coordinates {(2, 0.0522)};
\addplot[fill=amberc!50, draw=amberc] coordinates {(3, 0.0313)};
\addplot[fill=tealc!75, draw=navy, very thick] coordinates {(4, 0.0057)};

\node[font=\scriptsize\bfseries, color=slatec, above] at (axis cs:1,0.7742) {0.774};
\node[font=\scriptsize\bfseries, color=crimsonc, above] at (axis cs:2,0.0522) {0.0522};
\node[font=\scriptsize\bfseries, color=amberc!85!black, above] at (axis cs:3,0.0313) {0.0313};
\node[font=\scriptsize\bfseries, color=navy, above] at (axis cs:4,0.0057) {0.0057};

\node[font=\tiny, color=slatec, above] at (axis cs:1,0.0023) {Top-1: 82\%};
\node[font=\tiny, color=crimsonc!90!black, above] at (axis cs:2,0.0023) {Top-1: 90\%};
\node[font=\tiny, color=amberc!70!black, above] at (axis cs:3,0.0023) {Top-1: 94\%};
\node[font=\tiny\bfseries, color=navy, above] at (axis cs:4,0.0115) {Top-1: 96\%};
\end{axis}
\end{tikzpicture}
\caption{Extreme-compression rescue on Llama-3.1-8B (64k, 1.1\% P2P).}
\end{subfigure}
\caption{\textbf{Impact of multipole far-field approximations (M2P) on end-to-end LLM fidelity.} (a)~Across both Llama-3.1-8B (64k) and Qwen2.5-7B (128k), \methodhp{} strictly dominates Quest and pure sparse pruning (\methoddrop{}) on the KL-vs-bandwidth Pareto frontier. (b)~At extreme compression on Llama-3.1-8B (only $1.1\%$ P2P leaves opened), \methoddrop{} degrades severely ($\text{KL}=0.0522$, $\text{PPL}=1.448$), whereas adding just $+1.2\%$ bytes of $p=0/p=2$ far-field restores $\text{KL}=0.0057$ ($9.2\times$ reduction) and $\text{PPL}=1.357$ (vs.\ exact $1.353$), beating Quest by $5.5\times$ while reading $25\%$ fewer bytes.}
\label{fig:fmm_ablation}
\end{figure*}

Table~\ref{tab:e2e_main} and Figure~\ref{fig:fmm_ablation} summarize end-to-end results across both architectures. Four findings stand out:
\begin{enumerate}
  \item \textbf{Near-Lossless 128k Decoding Down to 8.4\% KV Bytes ($11.9\times$ Compression):} On Qwen2.5-7B at 128k, \methodhp{} achieves \textbf{18.0~ms/tok} ($55.7$~tok/s, \textbf{1.45$\times$} full-model speedup vs.\ 26.1~ms/tok exact) with 3/3 needles, 100\% Top-1 agreement, and $\text{KL}=0.0007$ at 19.4\% bytes ($2.9\times$ better than Quest at 20.0\%). Pushing to \textbf{8.4\% KV bytes} (opening only $1.2\%$ of middle tokens in P2P!) still recovers 3/3 needles with 100\% Top-1 and $\text{KL}=0.0046$, beating Quest ($\text{KL}=0.0053$) while reading $24\%$ fewer bytes.
  \item \textbf{Dramatic Multipole Far-Field Rescue on Llama-3.1-8B (64k \& Full 128k):} On Llama-3.1-8B (zero hyperparameter changes), \methodhp{} delivers \textbf{1.44$\times$} end-to-end speedup at 64k ($28.2 \to 19.6$~ms/tok) with $\text{KL}=\mathbf{0.0006}$ (\textbf{33$\times$} lower than Quest, \textbf{16.7$\times$} lower than \methoddrop{}). Scaling to full \textbf{128k} on H100~NVL ($41.6$~GB VRAM), \methodhp{} achieves \textbf{100.0\% Top-1} (100/100 tokens verbatim!) and $\text{KL}=\mathbf{0.0007}$ at $19.5\%$ B (\textbf{25.6$\times$} lower than \methoddrop{}, \textbf{13.1$\times$} lower than Quest). At extreme compression—opening only \textbf{0.5\%} of middle tokens in P2P at 128k (\textbf{8.6\%} total KV bytes = $11.6\times$ compression)—\methoddrop{} degrades ($\text{PPL}=1.389$, $\text{KL}=0.0435$), whereas adding just $+1.0\%$ bytes of $p=0/p=2$ far-field restores $\text{PPL}=\mathbf{1.288}$ (vs.\ $1.281$ exact, $15.4\times$ less PPL error), cuts KL by \textbf{14.0$\times$} ($\mathbf{0.0031}$), and beats Quest ($0.0204$) by \textbf{6.6$\times$} with $28\%$ fewer bytes ($99.0\%$ vs.\ $95.0\%$ Top-1). Similarly at 64k (Figure~\ref{fig:fmm_ablation}b), $+1.2\%$ bytes of far-field cuts KL by \textbf{9.2$\times$} ($0.0522 \to 0.0057$) and beats Quest by \textbf{5.5$\times$}.
  \item \textbf{Zero-Degradation Online Streaming:} Incrementally streaming $16\text{k}\to 32\text{k}$ via GPU flushes achieves $100.0\%$ Top-1 and $\text{KL}=0.0009$ verbatim with exact generation.
  \item \textbf{Amdahl's Law Ceiling at $B=1$ BF16:} On RTX~5090, streaming 15.2--16.1~GB of BF16 model weights imposes a fixed $\sim 12$~ms/tok floor regardless of attention speed; our $1.45\times$ full-model speedup already captures $84\%$ of Amdahl's theoretical ceiling ($1.73\times$) at $B=1$ BF16, and scales further under batched serving ($B \ge 4$) or INT4/FP8 weight quantization where KV traffic dominates total latency.
\end{enumerate}

\subsection{Held-Out Real Literary Prose (\emph{Moby Dick}, 64k)}

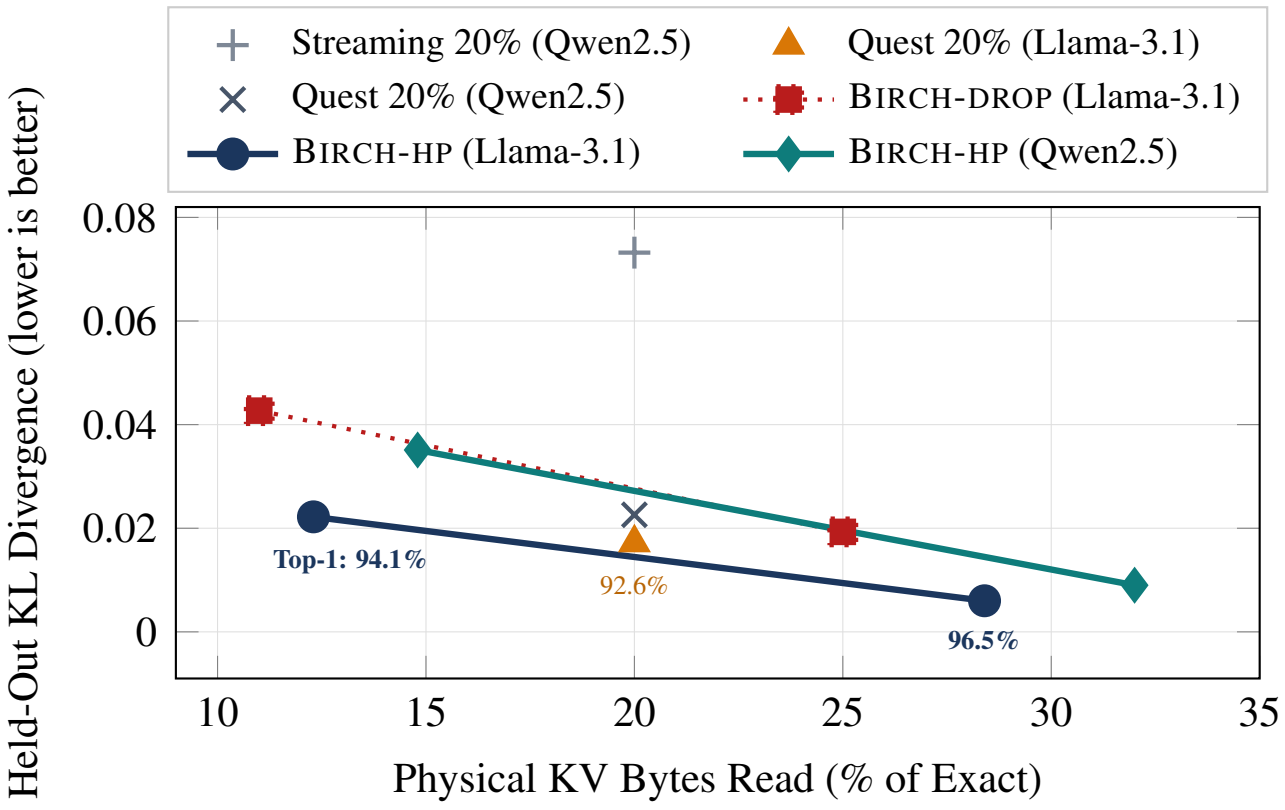
\begin{figure}[t]
\centering
\begin{tikzpicture}
\begin{axis}[
    width=\columnwidth,
    height=4.7cm,
    xlabel={Physical KV Bytes Read (\% of Exact)},
    ylabel={Held-Out KL Divergence (lower is better)},
    xmin=9, xmax=35,
    ymin=-0.009, ymax=0.082,
    scaled y ticks=false,
    ytick={0, 0.02, 0.04, 0.06, 0.08},
    yticklabels={0, 0.02, 0.04, 0.06, 0.08},
    grid=major,
    grid style={line width=.2pt, draw=gray!25},
    legend style={
        at={(0.5,1.03)},
        anchor=south,
        legend columns=2,
        font=\scriptsize,
        fill=white,
        draw=gray!40,
        cells={anchor=west},
        /tikz/every even column/.append style={column sep=0.25cm},
    },
    label style={font=\footnotesize},
    tick label style={font=\footnotesize},
    mark size=2.5pt,
]
\addplot[color=slatec!70, mark=+, only marks, mark size=3pt, thick] coordinates {
    (20.0, 0.0732)
};
\addlegendentry{Streaming 20\% (Qwen2.5)}

\addplot[color=amberc, mark=triangle*, only marks, mark size=3.2pt] coordinates {
    (20.0, 0.0172)
};
\addlegendentry{Quest 20\% (Llama-3.1)}

\addplot[color=slatec, mark=x, only marks, mark size=3.2pt, thick] coordinates {
    (20.0, 0.0226)
};
\addlegendentry{Quest 20\% (Qwen2.5)}

\addplot[color=crimsonc, mark=square*, thick, dotted] coordinates {
    (11.0, 0.0427) (25.0, 0.0193)
};
\addlegendentry{\methoddrop{} (Llama-3.1)}

\addplot[color=navy, mark=*, very thick] coordinates {
    (12.3, 0.0222) (28.4, 0.0060)
};
\addlegendentry{\methodhp{} (Llama-3.1)}

\addplot[color=tealc, mark=diamond*, very thick] coordinates {
    (14.8, 0.0351) (32.0, 0.0090)
};
\addlegendentry{\methodhp{} (Qwen2.5)}

\node[font=\tiny\bfseries, color=navy, below] at (axis cs:13.2,0.0195) {Top-1: 94.1\%};
\node[font=\tiny, color=amberc!85!black, below] at (axis cs:20.0,0.0145) {92.6\%};
\node[font=\tiny\bfseries, color=navy, below] at (axis cs:28.4,0.0038) {96.5\%};
\end{axis}
\end{tikzpicture}
\caption{\textbf{Held-out real literary prose (\emph{Moby Dick}, 64k prefill + 256 ground-truth tokens).} KL divergence vs.\ physical KV bytes across compact ($11$--$15\%$ B) and standard ($25$--$32\%$ B) operating points. \methodhp{} consistently outperforms \methoddrop{} at every byte budget and surpasses Quest's Top-1 agreement on Llama-3.1 already at $12.3\%$ KV bytes ($94.1\%$ vs.\ $92.6\%$).}
\label{fig:mobydick_lm}
\end{figure}

To test generalization on non-repetitive, diffuse natural language outside synthetic retrieval benchmarks, we prefill 65,535 tokens of Herman Melville's \emph{Moby Dick} (Project Gutenberg~\#2701) and evaluate true ground-truth language modeling perplexity, KL divergence, and Top-1 agreement over the next 256 unseen tokens (Table~\ref{tab:mobydick} and Figure~\ref{fig:mobydick_lm}).

\begin{table}[t]
\centering
\caption{\textbf{Held-out real literary prose (\emph{Moby Dick}, 64k prefill + 256 unseen ground-truth tokens).} Compact ($r_{\mathrm{sc}}\!=\!1.60$, $\tau_{\mathrm{p2p}}\!=\!0.015$, strictly $<20\%$ B) and standard ($r_{\mathrm{sc}}\!=\!1.35$, $\tau_{\mathrm{p2p}}\!=\!0.005$) regimes. Across both regimes and models, \methoddrop{} degrades true PPL while \methodhp{} eliminates PPL loss; on Llama-3.1, \methodhp{} at only \textbf{12.3\% B} already surpasses Quest (20\% B) in Top-1 agreement ($94.1\%$ vs.\ $92.6\%$) at $1.33\times$ full-model speedup.}
\label{tab:mobydick}
\setlength{\tabcolsep}{2.2pt}
\scriptsize
\begin{tabular}{@{}llrrrrr@{}}
\toprule
Model & Method & ms/tok & KV B\% & PPL & \textbf{KL} & \textbf{Top-1} \\
\midrule
\multirow{7}{*}{\shortstack[l]{Llama-3.1\\8B (64k)}}
  & Exact            & 28.0 & 100.0\% & 4.762 & 0.0000 & 100.0\% \\
& StreamingLLM     & 18.1 &  20.0\% & 4.766 & 0.0255 &  91.4\% \\
& Quest            & 51.1$^\dagger$ & 20.0\% & 4.724 & 0.0172 &  92.6\% \\
\cmidrule(lr){2-7}
& \methoddrop{} (comp.) & 21.0 & \textbf{11.0\%} & 4.942 & 0.0427 &  89.8\% \\
& \textbf{\methodhp{} (comp.)} & \textbf{21.1} & \textbf{12.3\%} & \textbf{4.691} & 0.0222 & \textbf{94.1\%} \\
& \methoddrop{} (std.)  & 29.2 &  25.0\% & 4.917 & 0.0193 &  94.1\% \\
& \textbf{\methodhp{} (std.)}  & 21.6 &  28.4\% & \textbf{4.781} & \textbf{0.0060} & \textbf{96.5\%} \\
\midrule
\multirow{7}{*}{\shortstack[l]{Qwen2.5\\7B (64k)}}
  & Exact            & 18.3 & 100.0\% & 13.872 & 0.0000 & 100.0\% \\
& StreamingLLM     & 15.1 &  20.0\% & 14.562 & 0.0732 &  86.3\% \\
& Quest            & 31.7$^\dagger$ & 20.0\% & 13.782 & 0.0226 &  91.8\% \\
\cmidrule(lr){2-7}
& \methoddrop{} (comp.) & 18.6 & \textbf{13.3\%} & 14.207 & 0.0375 &  89.8\% \\
& \textbf{\methodhp{} (comp.)} & 18.6 & \textbf{14.8\%} & \textbf{13.699} & 0.0351 &  90.2\% \\
& \methoddrop{} (std.)  & 18.6 &  28.1\% & 14.103 & 0.0127 &  89.5\% \\
& \textbf{\methodhp{} (std.)}  & 18.5 &  32.0\% & \textbf{13.775} & \textbf{0.0090} & \textbf{94.1\%} \\
\midrule
\multirow{5}{*}{\shortstack[l]{Llama-3.1\\8B (128k,\\H100)}}
  & Exact            & ---$^\ddagger$ & 100.0\% & 12.491 & 0.0000 & 100.0\% \\
& StreamingLLM     & ---$^\ddagger$ &  20.0\% & 13.737 & 0.1318 &  84.4\% \\
& Quest            & 78.7$^\dagger$ & 20.0\% & 12.464 & 0.0079 &  96.5\% \\
\cmidrule(lr){2-7}
& \methoddrop{} (comp.) & 35.7 &  \textbf{9.0\%} & 13.884 & 0.0881 &  85.9\% \\
& \textbf{\methodhp{} (comp.)} & \textbf{33.8} & \textbf{10.2\%} & \textbf{12.468} & \textbf{0.0185} & \textbf{95.7\%} \\
\bottomrule
\end{tabular}
\end{table}

Across both models, both sequence lengths (64k and 128k), and both bandwidth regimes, hard pruning (\methoddrop{}) degrades true ground-truth PPL—culminating in a \textbf{$+1.393$ PPL collapse} on 128k \emph{Moby Dick} ($13.884$ vs.\ $12.491$ exact, worse than StreamingLLM, with Top-1 dropping to $85.9\%$)—whereas \methodhp{} completely eliminates PPL degradation in every single configuration ($12.468$ vs.\ $12.491$ at 128k; $4.691$/$4.781$ vs.\ $4.762$ at 64k). At 128k on Llama-3.1-8B (H100~NVL, $37.4$~GB VRAM), adding just $+1.2\%$ bytes of $p=0/p=2$ far-field ($10.2\%$ total KV bytes, half of Quest's $20\%$ budget, opening only $1.5\%$ P2P leaves) cuts \methoddrop{}'s KL by \textbf{4.8$\times$} ($0.0881 \to 0.0185$) and recovers \textbf{$+9.8$ points of Top-1 agreement} ($85.9\% \to 95.7\%$, Top-5 $99.6\%$). At 64k on Llama-3.1-8B, \methodhp{} at only $12.3\%$ B already surpasses Quest ($20\%$) in Top-1 ($94.1\%$ vs.\ $92.6\%$) at $1.33\times$ full-model speedup, and reaches $\text{KL}=\mathbf{0.0060}$ ($96.5\%$ Top-1) at standard density.

\section{Related Work}
\label{sec:related}

\paragraph{Sparse and Eviction-Based KV-Cache Compression.}
StreamingLLM~\citep{xiao2024streamingllm}, H2O~\citep{zhang2023h2o}, and SnapKV~\citep{li2024snapkv} reduce KV memory by permanently evicting tokens outside sinks, recent windows, or historical heavy hitters; while effective for local fluency, permanent eviction destroys mid-context retrieval under changing queries. Query-aware retrieval methods—including Quest~\citep{tang2024quest}, RetrievalAttention~\citep{liu2024retrievalattention}, and LSH-based MagicPIG~\citep{chen2025magicpig}—retain the full KV cache and dynamically fetch relevant pages or tokens per decode query. However, all of these methods rely on \emph{hard zeroing} of unselected tokens (or Monte Carlo sampling variance in MagicPIG), whereas \method{} deterministically summarizes every unselected leaf through a continuous $p=0/p=2$ multipole far-field expansion (M2P).

\paragraph{Hierarchical, Kernel, and Multipole Attention.}
Prior connections between attention and $N$-body/kernel methods such as FMMformer~\citep{nguyen2021fmmformer} and KDEformer~\citep{zandieh2023kdeformer} targeted \emph{training-time} or fixed-grid sequence compression and generally required retraining or specialized architectures. In contrast, \method{} is strictly \textbf{training-free}, operates directly on pre-trained post-RoPE KV caches of modern GQA LLMs (Qwen2.5, Llama~3.1) without altering model weights, and pairs Stein-tilted rank-4 quadrupoles with a 98.2\%-bandwidth-efficient GPU Triton engine.

\section{Limitations and Future Work}
\label{sec:limitations}

First, \method{} reduces KV \emph{memory bandwidth} during decoding (by $5\times$--$12\times$), while still retaining the CSR-packed KV tensors in GPU VRAM for lossless P2P recall; integrating CPU/NVMe offloading of cold CSR leaves or 4-bit KV quantization inside P2P blocks is an orthogonal direction that reduces peak VRAM alongside bandwidth. Second, our end-to-end experiments focused on $B=1$ BF16 inference, where Amdahl's weight-streaming floor limits full-model speedup to $\sim 1.45\times$ despite $4.97\times$--$7.37\times$ attention kernel speedups; combining \method{} with continuous batching ($B=4$--$16$) and FP8/INT4 weight quantization will expose the full kernel speedup at the system level. Third, extending our single-level leaf routing to multi-level hierarchical GPU tree traversal (M2M) will further reduce the $O(M)$ routing pass once contexts exceed $512\text{k}$--$1\text{M}$ tokens, while full FMM-style M2L transfers offer an intriguing direction for many-query prefill and speculative decoding.

\section{Conclusion}
\label{sec:conclusion}

We introduced \textbf{\method{}}, a training-free, 100\% GPU-resident multipole treecode for long-context LLM KV-cache decoding. By combining a Stein-tilted rank-4 quadrupole operator (M2P), zero-sort Extreme-Value routing with GQA-group union, a Cholesky-QR GPU BIRCH builder (P2M), and a zero-padding CSR-packed Triton engine, \method{} achieves \textbf{1,760~GB/s} (\textbf{98.2\%} of RTX~5090 GDDR7 peak) and up to \textbf{7.37$\times$} attention kernel speedup at 256k context (and \textbf{1.93$\times$--2.00$\times$} on H100~NVL without Hopper retuning). Across both Qwen2.5-7B-Instruct and Llama-3.1-8B-Instruct up to full \textbf{128k} context, \method{} delivers up to \textbf{1.45$\times$} end-to-end speedup while preserving exact needle retrieval down to \textbf{8.4\%--8.6\% KV bytes} ($11.6\times$--$11.9\times$ compression, $0.5\%$ P2P), and demonstrates that a $1\%$--$3\%$ byte budget of multipole far-field approximations prevents the severe perplexity and KL collapse of pure sparse pruning—cutting KL by $9.2\times$--$25.6\times$ over hard pruning and outperforming Quest by $2.9\times$--$33\times$ across both long-context retrieval and held-out 128k literary prose.

\section*{Acknowledgement}

This work was completed using Antigravity Neon to generate the source code and edit the final publication.

\bibliographystyle{plainnat}
\bibliography{references}

\end{document}